\documentclass[11pt]{article}

\usepackage[preprint]{acl}
\usepackage{times}
\usepackage{latexsym}
\usepackage[T1]{fontenc}
\usepackage[utf8]{inputenc}
\usepackage{microtype}

\usepackage{graphicx}
\usepackage{subcaption}
\usepackage{booktabs}
\usepackage{multirow}
\usepackage{xcolor}
\usepackage{url}
\usepackage{amsmath}
\usepackage{amssymb}
\usepackage{mathtools}
\usepackage{amsthm}

\theoremstyle{plain}
\newtheorem{proposition}{Proposition}
\theoremstyle{remark}
\newtheorem{remark}{Remark}

\title{Fixed-Group Temporal Compression Breaks Cross-Shot Binding}

\author{
  Shaojun Zhou$^{1}$,
  Pengyu Wang$^{1}$,
  Chenkun Tan$^{1}$,
  Qirui Zhou$^{1}$,
  Yanxin Chen$^{1}$,
  Xipeng Qiu$^{1,2}$\thanks{\ Corresponding author.} \\
  $^{1}$Fudan University \qquad $^{2}$Shanghai Innovation Institute \\
  \texttt{sjzhou26@m.fudan.edu.cn}
}

\begin{document}
\maketitle

\begin{abstract}
Video-language models (Video-VLMs) compress consecutive frames into shared visual tokens to bound sequence length. While \citet{zhao2026essence} (\textsc{ESSENCE}) traced pixel-level \emph{double exposure} in Layer-0 3D-Patch convolutions to symmetric sum--difference kernels, we show that compositional visual-language binding across shot cuts degrades across three temporal compression paradigms, driven by cross-frame averaging that persists even when temporal order is preserved.
In the key-only Post-ViT 3D-Resampler (\textsc{MiniCPM-V-4.5}), temporal embeddings are added only to keys while values remain untagged, yielding near-symmetric pooling ($\cos{=}0.997$) that erases frame differences and drops cross-shot binding by $14.7$ pts ($20.4$ pts on split pairs) on our human-verified \textsc{DE-Bench} ($n{=}197$).
In \textsc{VideoChat3-4B}, pre-pooling 4-frame chunk attention preserves intra-clip order ($87.8\%$ synthetic), yet subsequent unweighted temporal mean pooling still causes a $13.2$-pt binding collapse dominated by cross-shot swap errors.
Existence and shared-attribute controls confirm that global attribute visibility stays largely intact, while standard generic-video post-training fails to close the gap.
Finally, Optimal Contiguous Partitioning (\textsc{OCP}) at matched $1\times$ tokens recovers $75.9\%$ of \textsc{MiniCPM}'s binding gap, while our public-benchmark analysis reveals real-video cut-crossing rates alongside the spatial-temporal tradeoff on rigid $t{=}2$ encoders.
\end{abstract}

\section{Introduction}
\label{sec:intro}

\begin{figure*}[t]
    \centering
    \includegraphics[width=0.98\textwidth]{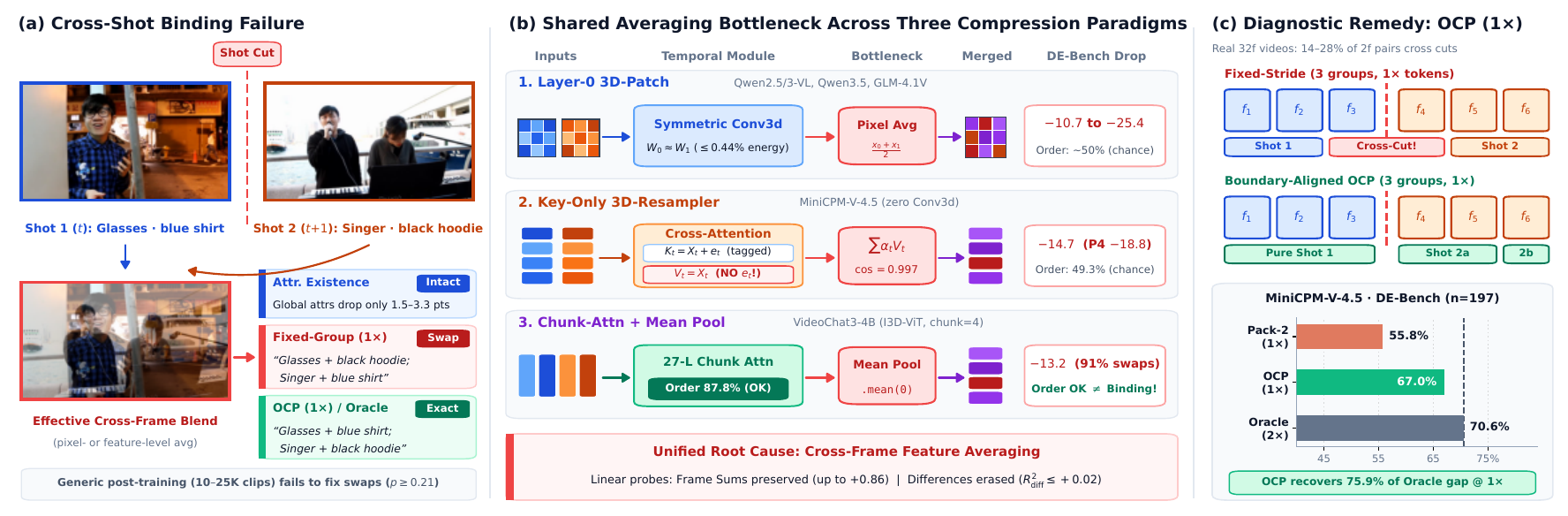}
    \caption{\textbf{Overview of Cross-Shot Binding Collapse across three Video-VLM paradigms.} \textbf{(a)} Fixed-stride compression blends frames across cuts, preserving global attribute existence yet swapping pairings (unfixed by generic post-training), whereas \textsc{OCP} ($1\times$) and Oracles recover exact binding. \textbf{(b)} Across 3D-Patch, key-only 3D-Resampler, and chunk-attention mean pooling, averaging erases frame differences ($R^2_{\text{diff}} \le 0.02$) even when order survives ($87.8\%$). \textbf{(c)} Boundary-aligned \textsc{OCP} ($1\times$) recovers $75.9\%$ of \textsc{MiniCPM}'s gap.}
    \label{fig:teaser}
\end{figure*}

Video-language models (Video-VLMs) compress consecutive frames into shared visual tokens to process multi-minute videos within practical context budgets \citep{wang2024qwen2vl,bai2025qwen3vl,bai2025qwen25vl,yu2025minicpmv45}. When fixed-stride frame groups straddle shot cuts, however, models frequently swap entity--attribute pairings across shots (Fig.~\ref{fig:teaser}). Three representative temporal compression paradigms appear across modern open models: (i) \textbf{Layer-0 3D-Patch convolutions} (\textsc{Qwen2.5-VL}, \textsc{Qwen3-VL}, \textsc{Qwen3.5}, \textsc{GLM-4.1V}; \citealp{bai2025qwen25vl,bai2025qwen3vl,qwen2026qwen35,hong2025glm41v}), (ii) \textbf{Post-ViT cross-attention 3D-Resamplers} (\textsc{MiniCPM-V-4.5}; \citealp{yu2025minicpmv45}), and (iii) \textbf{I3D-ViT chunk attention with temporal pooling} (\textsc{VideoChat3-4B}; \citealp{li2026videochat3}).

Under sparse sampling of long videos, fixed-stride frame groups frequently straddle hard shot cuts: across 150 sampled 32-frame videos from \textsc{LongVideoBench}, \textsc{Video-MME} Long, and \textsc{LVBench}, $14\%$--$28\%$ of fixed 2-frame pairs ($58\%$--$88\%$ of videos) and up to $50\%$ of fixed 4-frame groups cross abrupt cuts (Sec.~\ref{sec:public}). Recently, \citet{zhao2026essence} (\textsc{ESSENCE}) showed via sum--difference kernel decomposition ($W_+, W_-$) that Layer-0 3D-Patch stems blend cross-shot pixels (\emph{double exposure}), and proposed segment-aware frame unpairing with spatial downscaling.

Building on \textsc{ESSENCE} and the literature on visual binding and compositionality \citep{treisman1996binding,thrush2022winoground,yuksekgonul2023aro,campbell2024binding}, we ask whether cross-shot binding failure is unique to Layer-0 3D convolutions or reflects a broader consequence of cross-frame averaging. Across 8 open checkpoints from 5 model families (7 temporally compressed models plus the pure 2D-Patch control \textsc{InternVL3.5-8B}; \citealp{wang2025internvl35}), 4 diagnostic tasks, and 6 public video benchmarks, we make four contributions:

\begin{itemize}
    \setlength{\itemsep}{0.5pt}
    \setlength{\parskip}{0pt}
    \item \textbf{Unified cross-frame averaging (Sec.~\ref{sec:mech}).} Across 3D-Patch stems, key-only 3D-Resamplers (\textsc{MiniCPM-V-4.5}), and temporal mean pooling (\textsc{VideoChat3-4B}), probes recover frame sums while erasing differences (Ridge $R^2_{\text{diff}} \le 0.02$, MLP $< 0$). In particular, \textsc{VideoChat3-4B} preserves intra-clip order ($87.8\%$ synthetic) yet still collapses on binding, decoupling binding from order blindness.
    \item \textbf{Cross-Shot Binding and controls (Sec.~\ref{sec:collapse}).} Blind filtering and visual verification yield \textsc{DE-Bench} ($n{=}197$: 137 split and 60 \emph{Both}). Global attribute existence drops far less than cross-shot binding ($10.7$--$25.4$ points overall; up to $32.1$ on split pairs), with cross-shot swaps driving most errors.
    \item \textbf{Generic post-training limits (Sec.~\ref{sec:posttrain}).} On 10K--25K generic clips under matched controls, neither Layer-0 sum--difference tuning (\textsc{Qwen3.5-2B}) nor a 42M multiplexer with LoRA and KL distillation (\textsc{Qwen3-VL-8B}) closes the gap ($p \ge 0.21$).
    \item \textbf{Boundary alignment and public headroom (Secs.~\ref{sec:method}--\ref{sec:public}).} Optimal Contiguous Partitioning (\textsc{OCP}; \citealp{fisher1958grouping,jackson2005optimal}) cuts cross-cut groups by $5\times$--$10\times$ and recovers $75.9\%$ of \textsc{MiniCPM}'s gap at $1\times$ tokens, while $2\times$ Oracles gain at most $1.4$ points on standard long-video QA.
\end{itemize}

\section{Cross-Frame Averaging Across Three Compression Paradigms}
\label{sec:mech}

\begin{figure*}[t]
    \centering
    \includegraphics[width=0.80\textwidth]{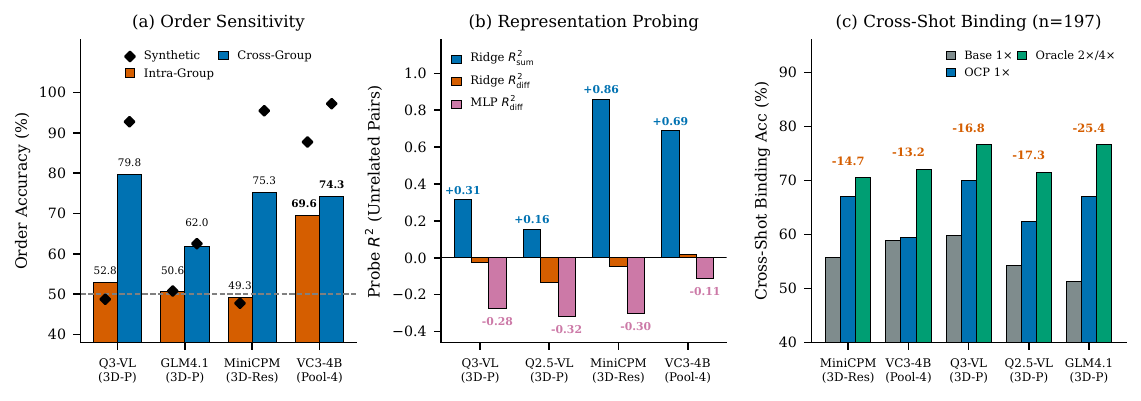}
    \caption{\textbf{Cross-paradigm order sensitivity, representation probing, and cross-shot binding collapse.}
    \textbf{(a)} Order Sensitivity (600 clips, $1{,}200$ judgments): 3D-Patch and key-only 3D-Resampler fall to chance ($48.5\%$--$52.8\%$), whereas chunk attention in \textsc{VideoChat3-4B} preserves order ($87.8\%$ synthetic).
    \textbf{(b)} Unrelated-pair probing: frame sums remain decodable while differences collapse ($R^2_{\text{diff}} \le 0.02$).
    \textbf{(c)} Cross-Shot Binding ($n{=}197$: 137 Split and 60 \emph{Both}) drops sharply across every compressed paradigm (orange: Base $1\times$ minus Oracle).}
    \label{fig:mech_chain}
\end{figure*}

\subsection{Architectural Sources of Feature Averaging}
\paragraph{Paradigm 1: Symmetric Layer-0 3D-Patch.}
Following \citet{zhao2026essence}, a temporal-$2$ 3D-Patch stem $z(x_0, x_1) = W_0 x_0 + W_1 x_1$ decomposes into symmetric sum $W_+ {=} W_0 {+} W_1$ and antisymmetric difference $W_- {=} W_0 {-} W_1$:
\begin{equation}
    z(x_0, x_1) = W_+ \tfrac{x_0 + x_1}{2} + W_- \tfrac{x_0 - x_1}{2}.
    \label{eq:sumdiff}
\end{equation}
Across our tested \textsc{Qwen} and \textsc{GLM} checkpoints, the squared Frobenius energy ratio $\|W_-\|_F^2 / \|W_+\|_F^2$ is at most $0.44\%$, so Layer 0 acts as an approximately unweighted pixel average.

\paragraph{Paradigm 2: Key-Only Post-ViT 3D-Resampler.}
\textsc{MiniCPM-V-4.5} \citep{yu2025minicpmv45} uses no 3D convolutions: a 2D SigLIP \citep{zhai2023siglip} ViT encodes each frame independently, and a single-layer cross-attention Resampler compresses a frame group $S_g$ into $M{=}64$ static queries $Q \in \mathbb{R}^{64 \times d}$. Unlike \textsc{Flamingo}'s Perceiver Resampler \citep{alayrac2022flamingo}, which adds temporal embeddings to frame inputs before both key and value projections, \textsc{MiniCPM-V-4.5}'s released implementation (Appendix~\ref{app:models}) adds temporal sinusoidal embeddings $e_t$ only to keys ($K_t {=} X_t {+} p_{\text{2D}} {+} e_t$, with 2D spatial embedding $p_{\text{2D}}$) while leaving values untagged ($V_t {=} X_t$). Each output query token $m \in \{1,\dots,M\}$ is therefore a weighted average of untagged frame values $\sum_{t \in S_g} \alpha_{m,t} V_t$, and trained attention weights behave nearly symmetrically across frames in a group.

\paragraph{Paradigm 3: I3D-ViT Chunk Attention with Temporal Pooling.}
\textsc{VideoChat3-4B} \citep{li2026videochat3} uses an inflated 27-layer I3D-ViT with learned temporal positional embeddings and \emph{joint spatiotemporal self-attention} within 4-frame chunks, followed by a patch merger combining $2{\times}2$ spatial pixel shuffle with unweighted temporal mean pooling across the 4 frames (Appendix~\ref{app:models}). Injecting temporal embeddings before joint chunk attention allows the model to retain intra-chunk order, yet final temporal mean pooling still averages multi-frame features into a shared token budget.

\subsection{Order Sensitivity and Representation Probing}
For 3D-Patch models, \textbf{Base $1\times$} encodes consecutive pairs $(x_{2k}, x_{2k+1})$ and \textbf{Oracle $2\times$} duplicates each frame $(x_t, x_t)$; for \textsc{MiniCPM}, \textbf{Pack-$k$} compresses $k$ frames into 64 tokens (Pack-1 $= 2\times$ Oracle, Pack-2 $= 1\times$, Pack-4 $= 0.5\times$); for \textsc{VideoChat3-4B}, \textbf{Base $1\times$} pools 4-frame chunks while \textbf{Oracle $4\times$} duplicates each frame $4\times$ to bypass cross-frame pooling.

\begin{table*}[t]
    \centering
    \scriptsize
    \setlength{\tabcolsep}{3.0pt}
    \resizebox{\textwidth}{!}{%
    \begin{tabular}{lcccccc}
        \toprule
        \textbf{Model (Paradigm)} & \textbf{Symmetry} & \textbf{Intra-Group Order} & \textbf{Cross-Group Order} & \textbf{Id.} & \textbf{Ridge} & \textbf{MLP} \\
        & ($\|W_-\|_F^2/\|W_+\|_F^2$ or $\cos$) & (Syn., All Flip) & (Syn., All Flip) & $R^2$ & $R^2_{\text{sum}}$ / $R^2_{\text{diff}}$ & $R^2_{\text{sum}}$ / $R^2_{\text{diff}}$ \\
        \midrule
        \textsc{Qwen3-VL-8B} (3D-Patch) & $0.12\%$ & $\mathbf{52.83\%}$ ($48.75\%$, $20.3\%$) & $79.75\%$ ($92.75\%$, $69.8\%$) & $0.992$ & $+0.314$ / $\mathbf{-0.028}$ & $+0.191$ / $\mathbf{-0.276}$ \\
        \textsc{Qwen2.5-VL-7B} (3D-Patch) & $0.18\%$ & $\mathbf{50.42\%}$ ($50.00\%$, $7.8\%$) & $59.33\%$ ($66.00\%$, $23.3\%$) & $0.987$ & $+0.156$ / $\mathbf{-0.136}$ & $+0.034$ / $\mathbf{-0.320}$ \\
        \textsc{GLM-4.1V-9B} (3D-Patch) & $0.006\%$ & $\mathbf{50.59\%}$ ($50.78\%$, $5.2\%$) & $61.95\%$ ($62.53\%$, $25.9\%$) & --- & --- & --- \\
        \textsc{Qwen3.5-2B} (3D-Patch) & $0.44\%$ & --- & --- & $1.000$ & $+0.232$ / $\mathbf{+0.015}$ & --- \\
        \midrule
        \textsc{MiniCPM-V-4.5} (3D-Res.\ P2) & $\cos {=} \mathbf{0.997}$ & $\mathbf{49.25\%}$ ($47.75\%$, $3.5\%$) & $75.25\%$ ($95.50\%$, $56.5\%$) & $0.994$ & $\mathbf{+0.860}$ / $\mathbf{-0.049}$ & $\mathbf{+0.780}$ / $\mathbf{-0.304}$ \\
        \textsc{MiniCPM-V-4.5} (3D-Res.\ P4) & Key-only ($V_t{=}X_t$) & $\mathbf{48.50\%}$ ($45.75\%$, $4.7\%$) & $75.25\%$ ($95.50\%$, $56.5\%$) & --- & --- & --- \\
        \midrule
        \textsc{VideoChat3-4B} (Chunk-Pool4) & $\cos {=} \mathbf{0.900}$ & $\mathbf{69.58\%}$ ($\mathbf{87.75\%}$, $42.8\%$) & $74.25\%$ ($97.25\%$, $52.8\%$) & $0.746$ & $\mathbf{+0.689}$ / $\mathbf{+0.018}$ & $\mathbf{+0.613}$ / $\mathbf{-0.114}$ \\
        \bottomrule
    \end{tabular}%
    }
    \caption{\textbf{Order sensitivity and representation probing across three temporal compression paradigms.}
    3D-Patch energy ratios replicate \citet{zhao2026essence} across our tested checkpoints (\textsc{Qwen3.5-9B}: $0.22\%$). Order sensitivity ($600{\times}2{=}1{,}200$ directional judgments; \textsc{GLM-4.1V} has $1.7\%$ thinking truncation; All Flip is the overall swap-flip rate across all 600 pairs) contrasts chance collapse in Paradigms 1--2 against preserved intra-clip order in \textsc{VideoChat3-4B}. Representation probes (500 unrelated + 200 identical pairs, video-disjoint) show that across \emph{all three} paradigms, frame sums remain decodable while frame differences collapse ($R^2_{\text{diff}} \le 0.018$ Ridge, $\le -0.114$ MLP).}
    \label{tab:mech}
\end{table*}

\paragraph{Order Sensitivity.}
Across 600 two-frame clips---400 from \textsc{SSv2} \citep{goyal2017ssv2} and 200 synthetic directional transitions ($1{,}200$ judgments)---grouping both frames reduces all three 3D-Patch models to chance ($50.4\%$--$52.8\%$) and drops \textsc{MiniCPM-V-4.5} from $75.3\%$ to $49.3\%$ ($95.5\% \to 47.8\%$ on synthetic clips). By contrast, \textsc{VideoChat3-4B} preserves intra-clip order, achieving $69.6\%$ overall and $87.8\%$ on synthetic clips (Table~\ref{tab:mech}).

\paragraph{Representation Probing.}
On 500 unrelated and 200 identical frame pairs (video-disjoint 80/20 split; Appendix~\ref{app:bench}), we train Ridge and two-layer GELU MLP probes to predict $(Y_a, Y_b)$, their sum, and their difference from compressed tokens $Z_{ab}$ (Table~\ref{tab:mech}, Fig.~\ref{fig:mech_chain}b). Identical-pair reconstruction (\textbf{Id.\ $R^2$}) confirms high probe fidelity across 3D-Patch models and \textsc{MiniCPM} ($0.99$--$1.00$; $0.75$ on \textsc{VideoChat3-4B} due to 1- vs.\ 2-frame length). Across 3D-Patch stems, both linear and nonlinear probes fail to recover $Y_{\text{diff}}$. On \textsc{MiniCPM}'s 64 Resampler tokens, swapping unrelated frames barely alters the representation ($\cos(Z_{ab}, Z_{ba}){=}0.997$): single-frame probes sit near the $0.50$ unweighted-average limit, frame sums remain strongly decodable ($R^2_{\text{sum}}{=}0.86$), and frame differences collapse below zero.

Probing \textsc{VideoChat3-4B} on 2-frame pairs explains why order preservation does not protect binding. Pre-pooling chunk attention gives a $5.8\times$ higher relative $\ell_2$ shift than \textsc{MiniCPM} ($\cos(Z_{ab}, Z_{ba}){=}0.900$), preserving the directional cue behind its $87.8\%$ order accuracy. Yet subsequent mean pooling still leaves single-frame probes near $0.48$, preserves frame sums ($R^2_{\text{sum}}{=}0.69$), and erases frame differences ($R^2_{\text{diff}} \le 0.02$)---an averaging bottleneck that 4-frame pooling only amplifies.

\section{Cross-Shot Binding Collapse and Existence Controls}
\label{sec:collapse}

\subsection{Diagnostic Suite and Human-Verified Protocol}
Using deterministic greedy decoding and exact presentation-timestamp (PTS) frame seeking on an aligned 16-frame $[0.05, 0.95]$ grid (details and prompts in Appendix~\ref{app:bench}; all significance tests are exact two-sided McNemar tests; \citealp{mcnemar1947note}), we evaluate four diagnostic tasks on real multi-minute videos:
\begin{itemize}
    \setlength{\itemsep}{0.5pt}
    \setlength{\parskip}{0pt}
    \item \textbf{Object Existence ($n{=}400$) and Attribute Existence ($n{=}400$).} Balanced 4-choice controls (\emph{Both / Only 1 / Only 2 / Neither}, 100 each) testing entity presence $(X, Y)$ and global attribute/setting presence $(P, Q)$ with unrelated-video distractors (text-only blind accuracy $21.0\%$--$26.0\%$).
    \item \textbf{Cross-Shot Binding (\textsc{DE-Bench}, $n{=}197$: 137 Split + 60 \emph{Both}).} We mine hard-cut pairs querying entity--attribute pairings with two split options $(X{+}P, Y{+}Q)$ / $(X{+}Q, Y{+}P)$ and two \emph{Both} options under a neutral prompt (\emph{``Which statement accurately describes what appears in the video?''}). Filtering text-only shortcuts via \textsc{Qwen3.5-9B} \citep{hsieh2023sugarcrepe} and visually verifying every pair yields $137$ split-attribute items plus $60$ real-video shared-attribute (\emph{Both}~$P$) items; text-only blind accuracy spans $34.0\%$--$47.2\%$ vs.\ $66.0\%$--$76.7\%$ Oracle (Appendix Table~\ref{tab:app_mcnemar}). We exclude \textsc{Qwen3.5-9B} from Table~\ref{tab:main_t2} due to video-mode option-A collapse under \texttt{no-think}, while retaining it on open-ended OCR and \textsc{Video-MME} Long (Appendix~\ref{app:models}). Ablations in Sections~\ref{sec:collapse} (32-frame), \ref{sec:posttrain}, and~\ref{sec:public} use the 137-item split subset (\textsc{DE-Bench-Split}) with an attribute-specific prompt (Appendix~\ref{app:bench}).
    \item \textbf{Dual-Shot OCR ($n{=}128$).} Open-ended exact text extraction from both shots, scored on \emph{Any-1}, \emph{Both-Exact}, and $\text{Recall} \equiv \frac{1}{2}(\text{Any-1}{+}\text{Both})$.
\end{itemize}

\begin{table*}[t]
    \centering
    \footnotesize
    \setlength{\tabcolsep}{3.0pt}
    \resizebox{\textwidth}{!}{%
    \begin{tabular}{llcccccc}
        \toprule
        \textbf{Paradigm} & \textbf{Model} & \textbf{Base (All: S / B)} & \textbf{OCP (All: S / B)} & \textbf{ESSENCE $1\times$} & \textbf{Oracle (All: S / B)} & \textbf{Collapse ($\Delta$ All / S)} & \textbf{OCP ($\Delta$ All)} \\
        \midrule
        2D-Patch (Ctrl) & \textsc{InternVL3.5-8B} & $73.10$ ($71.53$ / $76.67$) & \emph{N/A} & \emph{N/A} & \emph{N/A} & \multicolumn{2}{c}{Pure 2D Control (no temporal merge)} \\
        \midrule
        3D-Resampler & \textsc{MiniCPM-V-4.5} P2 & $55.84$ ($54.01$ / $60.00$) & $\mathbf{67.01}$ ($67.15$ / $66.67$)$^\ddagger$ & \emph{N/A} & $70.56$ ($74.45$ / $61.67$) & $-14.72^{***}$ / $-20.44$ & $+11.17^{***}$ \\
        3D-Resampler & \textsc{MiniCPM-V-4.5} P4 ($0.5\times$) & $51.78$ ($46.72$ / $63.33$) & $\mathbf{57.36}$ ($56.20$ / $60.00$) & \emph{N/A} & $70.56$ ($74.45$ / $61.67$) & $-18.78^{***}$ / $-27.74$ & $+5.58$ \\
        \midrule
        Chunk-Pool4 & \textsc{VideoChat3-4B} & $58.88$ ($60.58$ / $55.00$) & $\mathbf{59.39}$ ($64.23$ / $48.33$) & \emph{N/A} & $72.08$ ($75.18$ / $65.00$) & $-13.20^{***}$ / $-14.60$ & $+0.51$ \\
        \midrule
        3D-Patch ($t{=}2$) & \textsc{Qwen3-VL-8B} & $59.90$ ($50.36$ / $81.67$) & $70.05$ ($65.69$ / $80.00$) & $\mathbf{73.60}$ & $76.65$ ($72.99$ / $85.00$) & $-16.75^{***}$ / $-22.63$ & $+10.15^{**}$ \\
        3D-Patch ($t{=}2$) & \textsc{Qwen2.5-VL-7B} & $54.31$ ($51.09$ / $61.67$) & $62.44$ ($60.58$ / $66.67$) & $\mathbf{69.04}$ & $71.57$ ($70.80$ / $73.33$) & $-17.26^{***}$ / $-19.71$ & $+8.12^{*}$ \\
        3D-Patch ($t{=}2$) & \textsc{GLM-4.1V-9B} & $51.27$ ($43.07$ / $70.00$) & $67.01$ ($62.77$ / $76.67$) & $\mathbf{74.62}$ & $76.65$ ($75.18$ / $80.00$) & $-25.38^{***}$ / $-32.12$ & $+15.74^{***}$ \\
        3D-Patch ($t{=}2$) & \textsc{Qwen3.5-2B} & $55.33$ ($53.28$ / $60.00$) & $\mathbf{67.01}$ ($67.15$ / $66.67$) & --- & $65.99$ ($67.15$ / $63.33$) & $-10.66^{***}$ / $-13.87$ & $+11.68^{***}$ \\
        \bottomrule
    \end{tabular}%
    }
    \caption{\textbf{Cross-paradigm binding collapse and \textsc{OCP} recovery on \textsc{DE-Bench} ($n{=}197$: 137 Split [S] + 60 \emph{Both} [B], 16f).}
    Best $\le 1\times$ method per row is in \textbf{bold}; \emph{N/A} inapplicable, --- not evaluated; \textsc{ESSENCE} ($1/\sqrt{2}$ unpairing, Sec.~\ref{sec:public}) leads rigid $t{=}2$ rows via 100\% frame coverage. $^\ddagger$\textsc{MiniCPM} P2 unbounded \textsc{OCP} recovers $75.9\%$ of the gap; VRAM-safe $L_{\max}{=}3$ scores $62.44\%$ (S $62.04$ / B $63.33$, $44.8\%$ recovery). Exact McNemar on all 197 items: $^*p{<}0.05$, $^{**}p{<}0.01$, $^{***}p{<}0.001$ (Appendix Table~\ref{tab:app_mcnemar}).}
    \label{tab:main_t2}
\end{table*}

\subsection{Binding Collapse, Existence Controls, and Swap Errors}
\paragraph{Severe split-attribute collapse vs.\ smaller shared-attribute shifts.}
As shown in Table~\ref{tab:main_t2}, every temporally compressed model suffers a highly significant binding collapse ($p < 10^{-3}$ across all seven configurations), losing $10.7$ to $25.4$ points overall and up to $32.1$ points on split-attribute pairs against high Oracle ceilings ($66.0\%$--$76.7\%$). This collapse extends well beyond Layer-0 3D convolutions: \textsc{MiniCPM-V-4.5} drops $14.7$ points under Pack-2 ($18.8$ under Pack-4), and \textsc{VideoChat3-4B} drops $13.2$ points despite preserving $87.8\%$ intra-clip order. Across all models, degradation on the 60 shared-attribute (\emph{Both}) items is consistently smaller---near zero on \textsc{MiniCPM}, \textsc{Qwen3-VL}, and \textsc{Qwen3.5-2B} ($-3.3$ to $+1.7$ points, all $p \ge 0.625$), and moderate on \textsc{VideoChat3-4B}, \textsc{GLM-4.1V}, and \textsc{Qwen2.5-VL} ($-10.0$ to $-11.7$ points; $p{=}0.039$ on \textsc{Qwen2.5-VL}). Moreover, \textsc{OCP} improves \emph{Both}-60 on four of seven runs ($+5.0$ to $+6.7$ points) with no significant drop on any model ($p \ge 0.22$).

\begin{figure*}[t]
    \centering
    \includegraphics[width=0.74\textwidth]{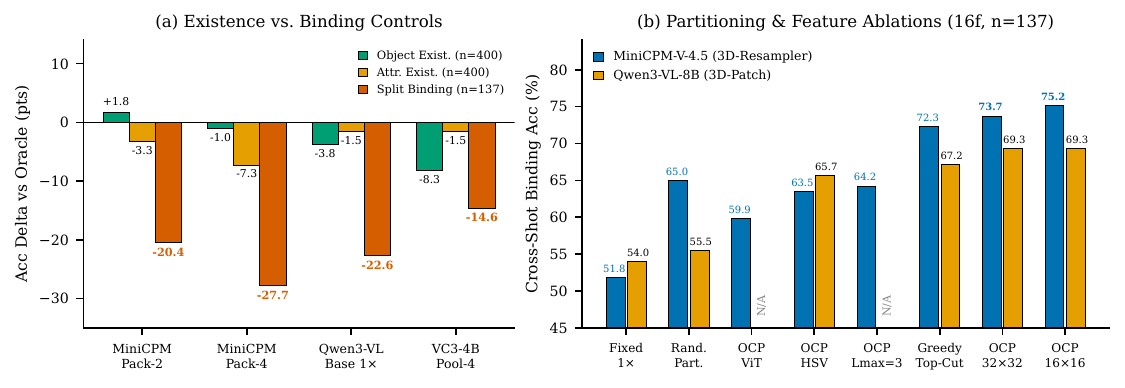}
    \caption{\textbf{(a) Existence vs.\ split-binding controls:} Global Attribute Existence degrades minimally across paradigms while neutral-prompt Split Binding ($n{=}137$) collapses sharply. \textbf{(b) Partitioning and feature ablations (\textsc{DE-Bench-Split}, $n{=}137$, 16f, attribute-specific prompt):} Unbounded RGB \textsc{OCP} outperforms Fixed, Random, Greedy Top-Cut, HSV, and 2D-ViT pooled features (Tables~\ref{tab:dissoc} and~\ref{tab:ablation}).}
    \label{fig:dissoc_abl}
\end{figure*}

\paragraph{Existence controls, swap errors, and conditional split accuracy.}
Table~\ref{tab:dissoc} and Fig.~\ref{fig:dissoc_abl}a further rule out simple global attribute blurring: across all three paradigms, Attribute Existence drops only $1.5$ to $3.3$ points at $1\times$ compression ($7.3$ at $0.5\times$ Pack-4), far less than Split Cross-Shot Binding ($14.6$ to $27.7$ points). On \textsc{VideoChat3-4B}, 4-frame pooling at $224{\times}224$ lowers Object Existence by $8.3$ points ($p < 10^{-5}$) while Attribute Existence stays flat ($-1.5$ points, $p{=}0.35$), yet its split-binding errors remain overwhelmingly cross-shot swaps.

Error decomposition on the 137 split items provides direct behavioral evidence of feature superposition:
\begin{itemize}
    \setlength{\itemsep}{1pt}
    \setlength{\parskip}{0pt}
    \item \textbf{\textsc{MiniCPM-V-4.5}:} Pack-2 adds 28 errors over Pack-1 ($35 \to 63$), of which 25 ($89.3\%$) are cross-shot swaps $(X{+}Q, Y{+}P)$ ($81.0\%$ of all Base errors); \textsc{OCP} removes 17 of those swaps ($51 \to 34$).
    \item \textbf{\textsc{VideoChat3-4B}:} Base $1\times$ adds 20 errors over Oracle ($34 \to 54$), with swaps jumping from 25 to 49 ($90.7\%$ of all Base errors).
    \item \textbf{\textsc{Qwen3-VL-8B}:} Base $1\times$ adds 31 errors over Oracle ($37 \to 68$), split evenly between cross-shot swaps ($+15$) and \emph{Both} confusions ($+16$).
\end{itemize}
Under \emph{conditional split accuracy} (excluding \emph{Both} predictions on the 137 split items), \textsc{MiniCPM} still drops from $79.7\%$ to $59.2\%$ (recovering to $73.0\%$ under \textsc{OCP}), \textsc{VideoChat3-4B} drops from $80.5\%$ to $62.9\%$ ($69.3\%$ under \textsc{OCP}), and \textsc{Qwen3-VL} drops from $84.7\%$ to $67.6\%$ ($79.6\%$ under \textsc{OCP}).

\paragraph{Frame-density decoupling.}
Although \textsc{MiniCPM} enables packing above 180 frames by default (making 16-frame evaluation a sparse stress test), 32-frame sampling on \textsc{DE-Bench-Split} (attribute-specific prompt) halves the inter-frame interval so Pack-2 avoids cuts ($67.9\%$ vs.\ $65.0\%$ Oracle; unbounded \textsc{OCP} slips to $62.8\%$ when static runs over-group into 64 tokens). Pack-4, however, re-crosses cuts and immediately re-triggers collapse ($-11.0$ points; Appendix Table~\ref{tab:app_32f}).

\begin{table}[t]
    \centering
    \scriptsize
    \setlength{\tabcolsep}{2.6pt}
    \begin{tabular}{lccc}
        \toprule
        \textbf{Model} & \textbf{Obj.\ Exist.\ ($\Delta$)} & \textbf{Attr.\ Exist.\ ($\Delta$)} & \textbf{Split Bind ($\Delta$)} \\
        \midrule
        \textsc{MiniCPM} P2 & $71.00$ ($\mathbf{+1.75}$) & $53.75$ ($\mathbf{-3.25}$) & $54.01$ ($\mathbf{-20.44}$) \\
        \textsc{MiniCPM} P4 & $68.25$ ($\mathbf{-1.00}$) & $49.75$ ($-7.25$) & $46.72$ ($\mathbf{-27.74}$) \\
        \textsc{Qwen3-VL} & $70.50$ ($-3.75$) & $51.75$ ($\mathbf{-1.50}$) & $50.36$ ($\mathbf{-22.63}$) \\
        \textsc{VideoChat3-4B} & $42.25$ ($-8.25$) & $42.00$ ($\mathbf{-1.50}$) & $60.58$ ($\mathbf{-14.60}$) \\
        \bottomrule
    \end{tabular}
    \caption{\textbf{Existence vs.\ split-binding controls on aligned $[0.05, 0.95]$ grids.} $\Delta$ is compressed minus Oracle (Object/Attribute Existence $n{=}400$, blind $21\%$--$26\%$; neutral-prompt Split Binding $n{=}137$).}
    \label{tab:dissoc}
\end{table}

\section{Limits of Standard Generic Adaptation}
\label{sec:posttrain}

We test whether standard generic-video post-training budgets (10K--25K clips) can break weight symmetry or learn cross-shot multiplexing under matched-data controls (Table~\ref{tab:posttrain}; hyperparameters in Appendix~\ref{app:posttrain}):
\begin{enumerate}
    \setlength{\itemsep}{0.5pt}
    \setlength{\parskip}{0pt}
    \item \textbf{Layer-0 Sum--Diff (\textsc{Qwen3.5-2B}).} Reparameterizing $W_0{=}S{+}D,\, W_1{=}S{-}D$ from the pretrained kernels (Appendix~\ref{app:posttrain}) across visual MSE, Oracle KL, and SFT barely moves difference energy ($0.44\% \to 0.53\%$, $1.2\times$), leaves $R^2_{\text{diff}} \approx 0$, and fails to beat control on \textsc{DE-Bench-Split} ($54.0\%$ vs.\ $58.4\%, p{=}0.21$).
    \item \textbf{42M Post-ViT Multiplexer + LoRA + KL (\textsc{Qwen3-VL-8B}).} Combining frozen-ViT pairs $(H_a, H_b)$ via a 42M gated multiplexer (image-invariant at $\Delta{=}0$; Appendix~\ref{app:posttrain}) with rank-32 LoRA \citep{hu2022lora} and Oracle KL on 11.2K \textsc{LLaVA-Video} clips likewise yields no significant gain over control ($56.9\%$ vs.\ $53.3\%, p{=}0.41$; Oracle $67.2\%$).
\end{enumerate}

\begin{table}[t]
    \centering
    \scriptsize
    \setlength{\tabcolsep}{1.3pt}
    \begin{tabular}{llccc}
        \toprule
        \textbf{Intervention} & \textbf{Metric} & \textbf{Ctrl} & \textbf{Method} & \textbf{$\Delta$ ($p$)} \\
        \midrule
        Sum--Diff (2B, 25K) & $\|W_-\|^2/\|W_+\|^2$ & $0.444\%$ & $0.532\%$ & $1.2\times$ \\
        Sum--Diff (2B, 25K) & Post $R^2_{\text{diff}}$ & $0.015$ & $0.013$ & $-0.002$ \\
        Sum--Diff (2B, 25K) & Binding (137) & $58.39$ & $54.01$ & $-4.38$ ($0.21$) \\
        Mux (8B, 11.2K) & Binding (137) & $53.28$ & $56.93$ & $+3.65$ ($0.41$) \\
        \midrule
        \textbf{Cross-Cut} (2B, 200) & $\|W_-\|^2/\|W_+\|^2$ & $0.445\%$ & $\mathbf{7.89\%}$ & $\mathbf{17.7\times}$ \\
        \textbf{Cross-Cut} (2B, 200) & Post $R^2_{\text{sum}}$ & $0.261$ & $\mathbf{0.581}$ & $+0.320$ \\
        \textbf{Cross-Cut} (2B, 200) & Post $R^2_{\text{diff}}$ & $0.013$ & $0.005$ & $-0.008$ \\
        \bottomrule
    \end{tabular}
    \caption{\textbf{Generic post-training vs.\ targeted cross-cut control.} Generic SFT starves symmetry breaking ($0.44\%{\to}0.53\%$), while 200 cross-cut steps grow $\|W_-\|_F^2/\|W_+\|_F^2$ $17.7\times$ yet leave $R^2_{\text{diff}}{\approx}0$ (\textsc{DE-Bench-Split}: 2B Oracle $65.69$, 8B $67.15$; Ctrl: matched SFT top 4, base bottom 3; 256px 400/100 split).}
    \label{tab:posttrain}
\end{table}

\paragraph{Targeted Cross-Cut Positive Control.}
Running a single-GPU \textsc{Qwen3.5-2B} Layer-0 sum--diff warmup for 200 steps on 100\% probe-disjoint cross-cut pairs (Appendix~\ref{app:posttrain}) grows difference energy $17.7\times$ ($0.445\% \to 7.89\%$), confirming same-shot corpora starve symmetry breaking. Yet the ViT routes this capacity into sum features ($R^2_{\text{sum}}: 0.26 \to 0.58$) while $R^2_{\text{diff}}$ stays near zero ($0.005$): lightweight Layer-0 tuning cannot unwind pretrained pooling and shifts features off the frozen LLM manifold ($33.5\%$ on \textsc{DE-Bench}, $n{=}197$).

\section{Diagnostic Boundary Alignment via Optimal Contiguous Partitioning}
\label{sec:method}

To test how much binding loss comes purely from cut-crossing group boundaries without altering model weights, we apply \textbf{Optimal Contiguous Partitioning (\textsc{OCP})}---classical within-group variance contiguous-partition DP \citep{fisher1958grouping,jackson2005optimal}, related to DP temporal segmentation in \textsc{HoliTom} \citep{shao2025holitom} and dynamic token merging in \textsc{DyTo} \citep{zhang2025dyto}. Given $T$ frames with low-resolution descriptors $\phi(x_t) \in [0, 1]^D$ (default: $32{\times}32$ bilinear RGB scaled by $1/255$), target group count $G$ ($T/2$ for $1\times$ 3D-Patch/Pack-2; $T/4$ for Pack-4/Pool-4), and optional maximum group size $L_{\max}$, we minimize within-group variance:
\begin{equation}
    \min_{\substack{0 = b_0 < \dots < b_G = T \\ b_g - b_{g-1} \le L_{\max}}} \sum_{g=1}^{G} \sum_{t=b_{g-1}}^{b_g - 1} \left\| \phi(x_t) - \bar{\phi}_g \right\|_2^2.
    \label{eq:dp}
\end{equation}
Using $\mathcal{O}(D)$ prefix-sum segment-cost queries, Eq.~\eqref{eq:dp} runs in $\mathcal{O}(D T^2 + G T^2)$ time ($1.30$\,ms at $T{=}16$, $4.23$\,ms at $T{=}32$; pseudocode and a constant-velocity uniform-partition property in Appendix~\ref{app:method_details}).

\paragraph{Architecture-Specific Mapping at $1\times$ Tokens.}
(1) \textbf{3D-Resampler (\textsc{MiniCPM}):} pass segments directly as temporal group indices (zero dropped frames, exact $G{\times}64$ tokens); setting $L_{\max}{=}3$ prevents padding VRAM spikes on 32-frame static runs (Appendix~\ref{app:method_details}).
(2) \textbf{Rigid $t{=}2$ 3D-Patch (\textsc{Qwen-VL}, \textsc{GLM}):} map $S_g{=}[i,\dots,j]$ to $(x_i, x_j)$ with exact-PTS M-RoPE timestamps $(t_i, t_j)$, duplicating singletons $(x_i, x_i)$ and dropping interior frames when $|S_g| \ge 3$.
(3) \textbf{Chunk-Pool4 (\textsc{VideoChat3}):} resample each of the $G{=}4$ segments uniformly to 4 frames.

\section{Ablations, Public Benchmarks, and Tradeoffs}
\label{sec:public}

\subsection{Boundary-Alignment Recovery and Ablations}
On \textsc{DE-Bench} ($n{=}197$, Table~\ref{tab:main_t2}), \textsc{OCP} raises \textsc{MiniCPM-V-4.5} Pack-2 from $55.8\%$ to $62.4\%$ ($L_{\max}{=}3$) and $67.0\%$ (unbounded, recovering $75.9\%$ of the Oracle gap, $p < 10^{-3}$). It also improves all four 3D-Patch models by $8.1$ to $15.7$ points ($p \le 0.02$), trailing \textsc{ESSENCE} on rigid $t{=}2$ stems because \textsc{OCP} drops $23.1\%$ of 16-frame inputs. On \textsc{VideoChat3-4B}, a $+3.7$-point split gain is offset by \emph{Both}-60 ($-6.7, p{=}0.22$) for $+0.5$ overall, since $G{=}4$ groups cannot isolate videos with more than four shots. Table~\ref{tab:ablation} and Fig.~\ref{fig:dissoc_abl}b dissect each component on \textsc{DE-Bench-Split} ($n{=}137$):
\begin{itemize}
    \setlength{\itemsep}{1pt}
    \setlength{\parskip}{0pt}
    \item \textbf{Parity vs.\ content alignment:} Random Contiguous partitions break adversarial even-pair alignment ($+13.1$ points on \textsc{MiniCPM}, $+1.5$ on \textsc{Qwen3-VL}), while content-aware \textsc{OCP} adds a further $+8.8$ points on \textsc{MiniCPM} ($p{=}0.065$) and $+13.9$ on \textsc{Qwen3-VL} ($p{=}0.0026$).
    \item \textbf{Descriptor choice:} Compact $16{\times}16$ RGB matches or exceeds $32{\times}32$ RGB ($69.3\%$ on \textsc{Qwen3-VL}, $75.2\%$ on \textsc{MiniCPM}), whereas HSV histograms and mean-pooled 2D-ViT features lose spatial layout cues.
    \item \textbf{\textsc{OCP} vs.\ Greedy Top-$(G{-}1)$:} Greedy L2 cutting approaches unbounded \textsc{OCP} at 16 frames ($72.3\%$ vs.\ $73.7\%$), but triggers an even larger 32-frame padding-VRAM spike ($24.9$ vs.\ $24.2$\,GB; Table~\ref{tab:latency}).
\end{itemize}

\begin{table}[t]
    \centering
    \scriptsize
    \setlength{\tabcolsep}{2.8pt}
    \begin{tabular}{llcc}
        \toprule
        \textbf{Partitioning Method} & \textbf{Feature} & \textbf{Q3-VL} & \textbf{MiniCPM} \\
        \midrule
        Fixed Uniform ($1\times$) & --- & $54.01$ & $51.82$ \\
        Random Contiguous & --- & $55.47$ & $64.96$ \\
        Greedy Top-$(G{-}1)$ L2 & $32{\times}32$ RGB & $67.15$ & $72.26$ \\
        \textsc{OCP} ($L_{\max}{=}3$) & $32{\times}32$ RGB & ---$^*$ & $64.23$ \\
        \textsc{OCP} (Unbounded) & 2D-ViT Pooled & ---$^*$ & $59.85$ \\
        \textsc{OCP} (Unbounded) & HSV Hist.\ & $65.69$ & $63.50$ \\
        \textsc{OCP} (Unbounded) & $32{\times}32$ RGB & $\mathbf{69.34}$ & $73.72$ \\
        \textsc{OCP} (Unbounded) & $16{\times}16$ RGB & $\mathbf{69.34}$ & $\mathbf{75.18}$ \\
        \bottomrule
    \end{tabular}
    \caption{\textbf{Partitioning and feature ablations on \textsc{DE-Bench-Split} ($n{=}137$, 16f, attribute-specific prompt).} $^*$Evaluated on \textsc{MiniCPM}'s variable-length 3D-Resampler only.}
    \label{tab:ablation}
\end{table}

\subsection{Real-Video Cut Rates, Dual-OCR, and Public Benchmarks}
\begin{figure*}[t]
    \centering
    \includegraphics[width=0.70\textwidth]{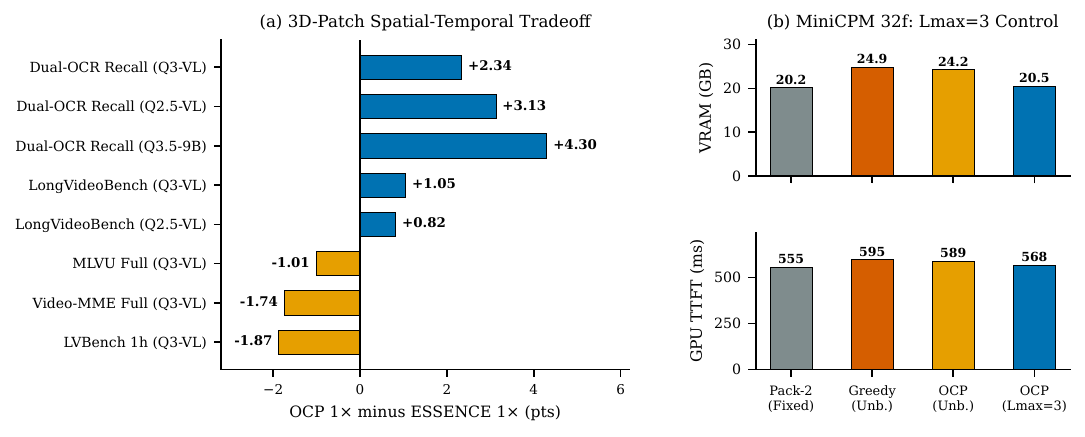}
    \caption{\textbf{(a) Spatial-temporal tradeoff on rigid $t{=}2$ 3D-Patch models:} \textsc{OCP} leads Dual-OCR Mean Recall (Both-Exact statistically tied, $p{=}1.00$) and \textsc{LongVideoBench} via full spatial resolution, whereas \textsc{ESSENCE} leads long/multi-event benchmarks via 100\% frame coverage. \textbf{(b) \textsc{MiniCPM} 32f VRAM and GPU TTFT (0-baseline):} $L_{\max}{=}3$ removes the $+4.0$--$4.7$\,GB padding spikes of unbounded \textsc{OCP} and Greedy.}
    \label{fig:pareto}
\end{figure*}

\paragraph{How often do fixed groups cross cuts in real long videos?}
Across 50 sampled 32-frame videos per benchmark (cut threshold $\ell_1{\ge}0.26, \text{RGB-hist}{\ge}0.35$), fixed 2-frame pairs cross abrupt cuts in $14.1\%$ of pairs on \textsc{LongVideoBench} ($58\%$ of videos), $27.8\%$ on \textsc{Video-MME} Long ($88\%$), and $27.1\%$ on \textsc{LVBench} ($84\%$); fixed 4-frame groups cross cuts in $28.5\%$, $49.0\%$, and $49.8\%$, respectively. \textsc{OCP} ($G{=}16$) reduces 2-frame cut crossings by $5\times$--$10\times$ (to $1.4\%$--$5.6\%$). Under \textsc{MiniCPM-V-4.5}'s official dense packing (360-frame Pack-2 / 540-frame Pack-3, 20 videos per benchmark), $90\%$--$100\%$ of long videos still contain cut-crossing groups ($6.0\%$--$24.9\%$ at Pack-2; $7.9\%$--$31.5\%$ at Pack-3).

We next evaluate Dual-Shot OCR ($n{=}128$) and 6 public benchmarks---\textsc{LongVideoBench} \citep{wu2024longvideobench}, \textsc{MLVU} \citep{zhou2024mlvu}, \textsc{Video-MME} \citep{fu2024videomme}, \textsc{LVBench} \citep{wang2024lvbench}, \textsc{TempCompass} \citep{liu2024tempcompass}, and \textsc{VideoMMMU-Perception} \citep{hu2025videommmu} (Appendix~\ref{app:extended})---comparing against native baselines and our reimplementation of the \textsc{ESSENCE} tokenizer-level budget rule \citep{zhao2026essence} (unpairing frames at $1/\sqrt{2}$ patch-aligned scale when $\overline{\Delta t}{>}2$\,s, omitting late-layer pruning).

\begin{table}[t]
    \centering
    \footnotesize
    \setlength{\tabcolsep}{3pt}
    \resizebox{\columnwidth}{!}{%
    \begin{tabular}{lcccc}
        \toprule
        \textbf{Model} & \textbf{Mode} & \textbf{Recall} & \textbf{Any-1} & \textbf{Both} \\
        \midrule
        \textsc{InternVL3.5} & 2D-Patch & $26.56$ & $43.75$ & $9.38$ \\
        \textsc{MiniCPM} P2 & Base / \textbf{OCP} & $29.30$ / $\mathbf{30.08}$ & $47.66$ / $\mathbf{50.78}$ & $\mathbf{10.94}$ / $9.38$ \\
        \textsc{MiniCPM} P4 & Base / \textbf{OCP} & $23.44$ / $\mathbf{26.56}$ & $39.06$ / $\mathbf{43.75}$ & $7.81$ / $\mathbf{9.38}$ \\
        \midrule
        \multirow{3}{*}{\textsc{Qwen3-VL-8B}} & Base $1\times$ & $26.56$ & $39.84$ & $13.28$ \\
         & ESSENCE & $29.30$ & $44.53$ & $\mathbf{14.06}$ \\
         & \textbf{OCP $1\times$} & $\mathbf{31.64}$ & $\mathbf{50.00}$ & $13.28$ \\
        \midrule
        \multirow{3}{*}{\textsc{Qwen2.5-VL-7B}} & Base $1\times$ & $26.56$ & $42.19$ & $10.94$ \\
         & ESSENCE & $27.73$ & $43.75$ & $\mathbf{11.72}$ \\
         & \textbf{OCP $1\times$} & $\mathbf{30.86}$ & $\mathbf{50.78}$ & $10.94$ \\
        \midrule
        \multirow{3}{*}{\textsc{Qwen3.5-9B}} & Base $1\times$ & $30.08$ & $45.31$ & $\mathbf{14.84}$ \\
         & ESSENCE & $30.08$ & $46.09$ & $14.06$ \\
         & \textbf{OCP $1\times$} & $\mathbf{34.38}$ & $\mathbf{53.91}$ & $\mathbf{14.84}$ \\
        \bottomrule
    \end{tabular}%
    }
    \caption{\textbf{Dual-Shot OCR ($n{=}128$, 16f).} Best $\le 1\times$ method in \textbf{bold}. \textsc{OCP} consistently improves Any-1 over \textsc{ESSENCE} on all three 3D-Patch models via full spatial resolution, while Both-Exact stays nearly tied.}
    \label{tab:ocr}
\end{table}

\begin{table*}[t]
    \centering
    \footnotesize
    \setlength{\tabcolsep}{3.3pt}
    \resizebox{\textwidth}{!}{%
    \begin{tabular}{llcccc}
        \toprule
        \textbf{Public Benchmark (N, Frames)} & \textbf{Model} & \textbf{Base $1\times$} & \textbf{OCP $1\times$} & \textbf{ESSENCE $1\times$} & \textbf{Summary / $2\times$ Oracle Reference} \\
        \midrule
        \textsc{LongVideoBench} (1,337, 32f) & \textsc{Qwen3-VL-8B} & $59.39$ & $\mathbf{59.91}$ & $58.86$ & $+0.52$ vs.\ Base ($p{=}0.65$); $+1.05$ vs.\ ESS \\
        \textsc{LongVideoBench} (1,337, 32f) & \textsc{Qwen2.5-VL-7B} & $55.27$ & $\mathbf{57.74}$ & $56.92$ & $+2.47$ vs.\ Base ($p{=}0.010$) \\
        \textsc{LongVideoBench} (1,337, 32f) & \textsc{MiniCPM-V-4.5} & $58.34$ & $\mathbf{58.56}$ ($58.49^\dagger$) & \emph{N/A} & $+0.22$ ($p{=}0.85$); \textbf{Pack-1 $2\times$ Oracle: $59.76$} \\
        \midrule
        \textsc{MLVU} Full (2,174, 32f) & \textsc{Qwen3-VL-8B} & $64.67$ & $66.19$ & $\mathbf{67.20}$ & $+1.52$ vs.\ Base ($p{=}0.071$); ESS vs.\ OCP $p{=}0.18$ \\
        \textsc{MLVU} Full (2,174, 32f) & \textsc{MiniCPM-V-4.5} & $67.66$ & $67.71$ ($\mathbf{67.76}^\dagger$) & \emph{N/A} & Near parity ($+0.09$) \\
        \midrule
        \textsc{Video-MME} Full (2,700, 32f) & \textsc{Qwen3-VL-8B} & $63.85$ & $63.78$ & $\mathbf{65.52}$ & OCP vs.\ Base $p{=}0.95$; \textbf{ESS $>$ OCP} ($p{=}0.008$) \\
        \textsc{Video-MME} Long (900, 32f) & \textsc{Qwen3.5-9B} & $53.67$ & $54.33$ & $\mathbf{57.11}$ & ESSENCE $+2.78$ over OCP \\
        \textsc{Video-MME} Long (900, 32f) & \textsc{MiniCPM-V-4.5} & $\mathbf{54.78}$ & $53.33$ ($54.44^\dagger$) & \emph{N/A} & $L_{\max}{=}3$: $-0.33$; \textbf{Pack-1 $2\times$ Oracle: $55.11$} \\
        \midrule
        \textsc{LVBench} (1,549, 32f, 1h) & \textsc{Qwen3-VL-8B} & $39.12$ & $39.19$ & $\mathbf{41.06}$ & $28.7\%$ frames dropped by rigid $t{=}2$ OCP on 1h clips \\
        \textsc{TempCompass} (1,580, 16f) & \textsc{Qwen3-VL-8B} & $73.42$ & $\mathbf{73.54}$ & $73.42$ & $+0.13$, no regression ($p{=}0.92$) \\
        \textsc{TempCompass} (1,580, 16f) & \textsc{MiniCPM-V-4.5} & $\mathbf{73.92}$ & $73.54$ & \emph{N/A} & $-0.38$, near parity \\
        \bottomrule
    \end{tabular}%
    }
    \caption{\textbf{Public video benchmarks ($\le 1\times$ tokens).} Best $\le 1\times$ method in \textbf{bold}; $^\dagger$\textsc{MiniCPM} $L_{\max}{=}3$. \textsc{ESSENCE} uses $2{,}688$ vs.\ $3{,}040$ tokens on \textsc{Qwen3-VL} 32f ($-11.6\%$), and equals Base $1\times$ on short 16f \textsc{TempCompass} clips ($\overline{\Delta t} \le 2$\,s).}
    \label{tab:public}
\end{table*}

\paragraph{Spatial-Temporal Tradeoff and Benchmark Headroom.}
Tables~\ref{tab:ocr}--\ref{tab:public} and Fig.~\ref{fig:pareto}a highlight two practical tradeoffs. On rigid $t{=}2$ encoders, \textsc{OCP} preserves full spatial resolution---improving Dual-OCR Any-1 and \textsc{LongVideoBench} (\textsc{Qwen2.5-VL} $+2.5$ points, $p{=}0.010$)---but drops $27\%$--$29\%$ of frames inside $|S_g|{\ge}3$ segments at 32 frames (Appendix~\ref{app:method_details}). As a result, \textsc{ESSENCE} leads on broad long-video benchmarks (\textsc{Video-MME} Full $p{=}0.008$, \textsc{LVBench} $+1.9$ points) while using $11.6\%$ fewer tokens. On \textsc{MiniCPM-V-4.5}, scores on coarse long-video benchmarks remain nearly flat even under a $2\times$ Oracle ($+0.3$ points on \textsc{Video-MME} Long, $+1.4$ on \textsc{LongVideoBench}). By contrast, perception-dense \textsc{VideoMMMU-Perception} drops $4.7$ points under compression ($73.3\% \to 68.7\%$, recovering to $70.3\%$ with \textsc{OCP}; Appendix~\ref{app:extended}), indicating that coarse long-video QA rarely stresses cross-shot binding.

\subsection{Single-H200 Latency and Memory}
Table~\ref{tab:latency} reports GPU and end-to-end TTFT (with CPU resize/DP prep) over 18 timed videos (after 2 warmups). At 32 frames, \textsc{OCP} matches \textsc{Qwen3-VL-8B} Base GPU latency and VRAM with $35.7$\,ms of CPU prep ($4.23$\,ms DP plus $31.4$\,ms resize), while $L_{\max}{=}3$ removes the $4.0$--$4.7$\,GB padding spikes on \textsc{MiniCPM-V-4.5}.

\begin{table}[t]
    \centering
    \scriptsize
    \setlength{\tabcolsep}{1.7pt}
    \begin{tabular}{llcccc}
        \toprule
        \textbf{Model (32f)} & \textbf{Method} & \textbf{Tok.} & \textbf{GPU (ms)} & \textbf{E2E (ms)} & \textbf{VRAM (GB)} \\
        \midrule
        \multirow{3}{*}{\textsc{Qwen3-VL}} & Base $1\times$ & $3040$ & $186.3$ & $186.3$ & $17.36$ \\
         & \textbf{OCP $1\times$} & $3040$ & $185.4$ & $221.1$ & $17.36$ \\
         & ESSENCE $1\times$ & $2688$ & $185.0$ & $189.1$ & $17.28$ \\
        \midrule
        \multirow{5}{*}{\textsc{MiniCPM}} & Pack-1 ($2\times$) & $2048$ & $598.9$ & $598.9$ & $20.20$ \\
         & Pack-2 ($1\times$) & $1024$ & $555.1$ & $555.1$ & $20.20$ \\
         & Greedy (Unb.) & $1024$ & $595.4$ & $624.2$ & $24.86$ \\
         & OCP (Unb.) & $1024$ & $588.8$ & $621.7$ & $24.24$ \\
         & \textbf{OCP ($L_{\max}{=}3$)} & $1024$ & $\mathbf{567.5}$ & $598.1$ & $\mathbf{20.53}$ \\
        \bottomrule
    \end{tabular}
    \caption{\textbf{Single-H200 GPU/E2E TTFT and Peak VRAM at 32f (18 timed videos).} Bold: lowest-overhead aligned variant; 16f in Appendix~\ref{app:extended}.}
    \label{tab:latency}
\end{table}

\section{Related Work}
\label{sec:related}
\paragraph{Temporal Compression and Token Merging.}
Video-VLMs compress tokens via Layer-0 3D-Patch stems \citep{wang2024qwen2vl,bai2025qwen3vl,bai2025qwen25vl,qwen2026qwen35,hong2025glm41v}, Post-ViT Resamplers and cross-attention bridges \citep{alayrac2022flamingo,yao2024minicpmv,yu2025minicpmv45,wang2026mossvideo,wang2026mossvl}, chunk-attention pooling (\textsc{VideoChat3-4B}; \citealp{li2026videochat3}), or 2D encoding \citep{chen2024internvl25,wang2025internvl35}. Inference token mergers/pruners \citep{bolya2023tome,chen2024fastv,yang2024visionzip,tao2024dycoke,zhang2025dyto,shen2025fastvid,shao2025holitom} reduce tokens, while \textsc{TransNet V2} \citep{soucek2024transnetv2} detects cuts. Closest to us, \textsc{ESSENCE} \citep{zhao2026essence} introduced 3D-Patch sum--diff decomposition ($W_+, W_-$) and moment unpairing; we unify all three paradigms, decouple binding from order blindness, isolate binding from existence, and test generic post-training limits.

\paragraph{Visual Binding and Benchmarks.}
Cognitive binding \citep{treisman1996binding}, image-VLM compositionality \citep{thrush2022winoground,yuksekgonul2023aro,hsieh2023sugarcrepe,campbell2024binding}, and multimodal alignment and dataset construction \citep{tan2025dpa,wang2025unifiedvisual} highlight how visual grounding can conflict with language priors. Whereas video benchmarks \citep{fu2024videomme,wu2024longvideobench,zhou2024mlvu,wang2024lvbench,liu2024tempcompass,zhang2024vinoground,shangguan2024tomato,saravanan2024velociti} test broad or short-clip reasoning, our suite isolates cross-shot binding from existence.

\section{Conclusion}
\label{sec:conclusion}

Cross-shot binding collapse is neither unique to Layer-0 3D convolutions nor merely order blindness. Across 3D-Patch stems, key-only 3D-Resamplers (\textsc{MiniCPM-V-4.5}), and chunk-attention pooling (\textsc{VideoChat3-4B}), cross-frame averaging erases frame differences ($R^2_{\text{diff}} \le 0.02$) and drives swap-dominated drops ($10.7$--$25.4$ points overall; up to $32.1$ on split pairs), even when intra-clip order survives ($87.8\%$ synthetic). Generic post-training fails to fix this collapse, whereas boundary-aligned \textsc{OCP} recovers $75.9\%$ of \textsc{MiniCPM}'s gap. Future Video-VLMs should combine variable-group compressors with boundary-aware grouping and value-side temporal separation.

\section*{Limitations}
\begin{enumerate}
    \setlength{\itemsep}{0.5pt}
    \setlength{\parskip}{0pt}
    \item \textbf{Diagnostic scale and cut-mining overlap:} \textsc{DE-Bench} ($n{=}197$) is compact and mines cuts via $64{\times}64$ RGB $\ell_1$ distance at even-aligned pairs, overlapping with RGB-based \textsc{OCP}. Scaling to larger independently annotated suites with learned shot detectors (\textsc{TransNet V2}) is an important next step.
    \item \textbf{Rigid $t{=}2$ tradeoffs and VRAM bounds:} On rigid $t{=}2$ encoders, \textsc{OCP} drops $27\%$--$29\%$ of frames on 32-frame long videos and trails \textsc{ESSENCE} on coarse long-video benchmarks, while capping $L_{\max}{=}3$ for VRAM safety on \textsc{MiniCPM} reduces 16-frame binding recovery from $75.9\%$ to $44.8\%$.
    \item \textbf{Constructive fixes:} Section~\ref{sec:posttrain} tests generic-video post-training (10K--25K clips, predominantly same-shot). End-to-end architectural fixes---such as value-side temporal modulation or slot-separated cross-attention---require larger-scale pretraining alignment to avoid trading off temporal order or general video QA, and remain an open challenge.
\end{enumerate}

\section*{Ethics Statement}
This paper diagnoses a reliability hazard where fixed-group temporal compression misattributes visual properties across shot cuts. All experiments use public research video datasets and open-weight models under their licenses, with no private data collected; diagnostic items were manually verified by the authors.

\bibliography{references}

\newpage
\onecolumn
\appendix

\section{Model Inventory and Decoding Configuration}
\label{app:models}

Table~\ref{tab:app_models} lists exact HuggingFace checkpoints, temporal compressors, and decoding hyperparameters. All runs use \texttt{bfloat16}, deterministic decoding (\texttt{do\_sample=False} greedy, except \textsc{MiniCPM-V-4.5} on \textsc{DE-Bench} which uses its official deterministic \texttt{sampling=False} default with \texttt{num\_beams=3}, held identical across all compared grouping modes), and exact-PTS decoding (\texttt{resize\_short=336}, except \textsc{VideoChat3-4B} at $224$ and \textsc{InternVL3.5-8B} at $448$; \textsc{Qwen2.5-VL-7B}'s processor omits per-frame \texttt{video\_metadata}). For \textsc{Qwen3.5-2B/9B} and \textsc{MiniCPM-V-4.5}, we set \texttt{enable\_thinking=False}; for \textsc{GLM-4.1V-9B-Thinking}, we allow \texttt{max\_new\_tokens=512} and parse the final option after \texttt{</think>} or inside \texttt{<answer>...</answer>}.

\begin{table*}[ht]
    \centering
    \footnotesize
    \setlength{\tabcolsep}{3.5pt}
    \resizebox{\textwidth}{!}{%
    \begin{tabular}{llllcc}
        \toprule
        \textbf{Model Name} & \textbf{HuggingFace Checkpoint ID} & \textbf{Temporal Compressor} & \textbf{ViT Hidden} & \textbf{Patch Align} & \textbf{Max New Tok.} \\
        \midrule
        \textsc{Qwen3-VL-8B} & \texttt{Qwen/Qwen3-VL-8B-Instruct} & Layer-0 3D-Patch ($t{=}2$) & $1152$ & $32$ & $32$ ($64$ OCR) \\
        \textsc{Qwen2.5-VL-7B} & \texttt{Qwen/Qwen2.5-VL-7B-Instruct} & Layer-0 3D-Patch ($t{=}2$) & $1280$ & $28$ & $32$ ($64$ OCR) \\
        \textsc{Qwen3.5-9B} & \texttt{Qwen/Qwen3.5-9B} & Layer-0 3D-Patch ($t{=}2$, held-out filter) & $1152$ & $32$ & $256$ (no-think) \\
        \textsc{Qwen3.5-2B} & \texttt{Qwen/Qwen3.5-2B} & Layer-0 3D-Patch ($t{=}2$) & $1024$ & $32$ & $32$ (no-think) \\
        \textsc{GLM-4.1V-9B} & \texttt{zai-org/GLM-4.1V-9B-Thinking} & Layer-0 3D-Patch ($t{=}2$) & $1536$ & $28$ & $512$ (think) \\
        \textsc{MiniCPM-V-4.5} & \texttt{openbmb/MiniCPM-V-4\_5} & 2D SigLIP + Key-Only 3D-Resampler & $1152$ & $14$ & $32$ ($64$ OCR) \\
        \textsc{VideoChat3-4B} & \texttt{MCG-NJU/VideoChat3-4B} & I3D-ViT Chunk-Attn + Mean Pool ($\text{chunk}{=}4$) & $1152$ & $14$ & $16$ \\
        \textsc{InternVL3.5-8B} & \texttt{OpenGVLab/InternVL3\_5-8B} & Pure 2D-Patch (Control) & $1024$ & $14$ & $32$ ($64$ OCR) \\
        \bottomrule
    \end{tabular}%
    }
    \caption{\textbf{Model inventory and decoding hyperparameters.} Frames are decoded with exact-PTS seeking (margins $[0.05, 0.95]$ for diagnostic tasks and $[0.02, 0.98]$ for public long-video benchmarks).}
    \label{tab:app_models}
\end{table*}

\paragraph{Code-Level Verification of Paradigms 2 and 3.}
In \texttt{openbmb/MiniCPM-V-4\_5} (\texttt{resampler.py}), temporal sinusoidal embeddings are added only to keys (\texttt{k = x + pos\_embed\_2d +\allowbreak\ pos\_embed\_temporal}) while values remain untagged (\texttt{v = x}), differing slightly from the technical report's high-level description. In \texttt{MCG-NJU/VideoChat3-4B} (\texttt{patch\_merger} in \texttt{modeling\_\allowbreak videochat3.py}), 4-frame chunk tokens undergo exact unweighted temporal averaging (\texttt{.mean(dim=0)}) after 27 layers of joint chunk self-attention.

\paragraph{Qwen3.5-9B Video-Mode Option-A Collapse.}
With thinking disabled (\texttt{max\_new\_tokens=256}), \textsc{Qwen3.5-9B} behaves normally in text-only Blind mode (option A chosen $16.4\%$), making it a clean held-out text-only blind filter, yet collapses strongly toward option A across all video modes on Cross-Shot Binding ($58.3\%$--$63.2\%$ option A predictions vs.\ shuffled four-way options). We therefore exclude it from Table~\ref{tab:main_t2}.

\section{Diagnostic Suite and Probing Protocol}
\label{app:bench}

\paragraph{Video Mining and Shot Isolation (\textsc{DE-Bench}).}
Videos are sourced from public multi-minute corpora (\textsc{LLaVA-Video-178K} \citep{zhang2024llavavideo} YouTube and \textsc{ActivityNet} \citep{cabaheilbron2015activitynet} splits plus public silent YouTube clips), strictly disjoint from \textsc{Video-MME} and all training data by YouTube ID. For each video sampled on the standard 16-frame uniform grid spanning $[0.05, 0.95]$ of video duration, we compute $64{\times}64$ RGB signatures and 16-bin RGB histograms and mine an even-aligned consecutive pair $(2k, 2k{+}1)$ satisfying four isolation criteria: (1) intra-pair cut $\ell_1(f_{2k}, f_{2k+1}) \ge 0.26$ and RGB histogram distance $\ge 0.35$; (2) left boundary $\ell_1(f_{2k}, f_{2k-1}) \ge 0.22$; (3) right boundary $\ell_1(f_{2k+1}, f_{2k+2}) \ge 0.22$; and (4) global uniqueness $\min_{j \notin \{2k, 2k+1\}} \ell_1(f_{2k}, f_j) \ge 0.18$ and $\min_{j \notin \{2k, 2k+1\}} \ell_1(f_{2k+1}, f_j) \ge 0.18$.

\paragraph{QA Generation, Blind Filtering, and Human Verification.}
For each mined pair $(f_{2k}, f_{2k+1})$, we present the two separate crisp frames to an open-weight VLM annotator (\textsc{Qwen3.8-Flash-Next}) with a strict $2{\times}2$ Cartesian-product schema extracting $(X, P)$ from frame 1 and $(Y, Q)$ from frame 2 such that $P, Q$ share the exact same semantic type, then shuffling the four options: \emph{($X{+}P, Y{+}Q$)}, \emph{($X{+}Q, Y{+}P$)}, \emph{(Both with $P$)}, and \emph{(Both with $Q$)}. To remove commonsense shortcuts without test-model leakage, we filter out items answered correctly by held-out text-only \textsc{Qwen3.5-9B} ($n{=}244$ remaining), and visually inspect all 244 exact-PTS frame pairs (assisted by multi-view pre-screening and author verification, blind to evaluated model predictions), discarding 36 commonsense/subtle items and 71 frame-mismatch/non-cut items to retain $137$ split-attribute items (\textsc{DE-Bench-Split}, which uses an attribute-specific split prompt such as \emph{``How are X and Y paired with their respective ...?''} in the ablations of Tables~\ref{tab:posttrain}, \ref{tab:ablation}, and~\ref{tab:app_32f}). To balance ground-truth answer types under an identical neutral prompt (\emph{``Which statement accurately describes what appears in the video?''}), we add $60$ real-video shared-attribute (\emph{Both}~$P$) items generated and single-frame verified with \textsc{MiniCPM-V-4.5}, then template-normalized and manually reviewed by the authors (note that \textsc{MiniCPM-V-4.5} scores lowest on \emph{Both}-60 Oracle at $61.67\%$ vs.\ $85.00\%$ for \textsc{Qwen3-VL}, ruling out self-favoring bias), forming the $n{=}197$ \textsc{DE-Bench} reported in Tables~\ref{tab:main_t2} and~\ref{tab:dissoc}. Whenever both frames contain clear text ($\mathrm{text}_a, \mathrm{text}_b$), we also generate an open-ended Dual-Shot OCR item ($n{=}128$). For Object Existence ($n{=}400$) and Attribute Existence ($n{=}400$), we sample 400 videos (100 \emph{Both}, 100 \emph{Only 1}, 100 \emph{Only 2}, 100 \emph{Neither}) and draw negative entities or attributes from unrelated videos.

For Dual-Shot OCR ($n{=}128$), let $\mathrm{norm}(s)$ lowercase $s$ and strip non-alphanumeric characters, and define \mbox{$h_{i,a} = \mathbb{I}[\mathrm{norm}(\mathrm{text}_{i,a}) \subseteq \mathrm{norm}(\hat{y}_i)]$} (analogously $h_{i,b}$):
\begin{align}
    \text{Any-1} &= \tfrac{1}{N}\textstyle\sum_{i=1}^N \mathbb{I}[h_{i,a} \lor h_{i,b}], \nonumber \\
    \text{Both} &= \tfrac{1}{N}\textstyle\sum_{i=1}^N \mathbb{I}[h_{i,a} \land h_{i,b}], \nonumber \\
    \text{Recall} &= \tfrac{1}{N}\textstyle\sum_{i=1}^N \tfrac{h_{i,a} + h_{i,b}}{2} \equiv \tfrac{1}{2}(\text{Any-1} + \text{Both}).
\end{align}

\paragraph{Verbatim Prompt Templates and Examples.}
\begin{itemize}
    \setlength{\itemsep}{1pt}
    \item \textbf{Object Existence:} \emph{``Regarding `the tall pine trunk' and `the uphill dirt road', which statement accurately describes what appears in the video?''} (A. Both / B. Neither / C. Only 1 / D. Only 2).
    \item \textbf{Attribute Existence:} \emph{``Regarding the visual attributes/settings `a pale yellow sky' and `a clear blue sky', which statement accurately describes what appears in the video?''} (A. Both / B. Neither / C. Only 1 / D. Only 2).
    \item \textbf{Cross-Shot Binding (Split \& \emph{Both}):} \emph{``Which statement accurately describes what appears in the video?''} (A. Both the yellow chicks and the wolves are on a blue surface / B. Both are on a brown surface / C. The yellow chicks are on a brown surface, and the wolves are on a blue surface / D. The yellow chicks are on a blue surface, and the wolves are on a brown surface).
    \item \textbf{Dual-Shot OCR:} \emph{``What exact text is printed on the side of the table tennis table in the first frame, and what exact main text appears on the sign in the second frame?''} ($\mathrm{text}_a{=}\text{``MT440''}$, $\mathrm{text}_b{=}\text{``AMANDARI ANTPOLO''}$).
    \item \textbf{Order Sensitivity:} Synthetic: \emph{``Does the lamp turn ON (dark $\to$ bright) or turn OFF? (A. ON / B. OFF).''} SSv2 ($20\%, 80\%$): \emph{``Which direction best describes the action? (A. left to right / B. right to left).''}
\end{itemize}

\paragraph{Linear and MLP Representation Probing Protocol.}
We pair mid-frames from 500 unrelated video pairs and 200 identical control pairs (strictly video-disjoint 80/20 splits), subsampling 16 tokens per pair. For 3D-Patch models, we hook the $2{\times}2$ spatial merger for $Z_{\text{pair}}{=}\text{ViT}([a,b])$, $Y_a{=}\text{ViT}([a,a])$, $Y_b{=}\text{ViT}([b,b])$. For \textsc{MiniCPM-V-4.5}, we extract the 64 output tokens of \texttt{model.resampler} for $Z_{ab}{=}\text{Res}([a,b], [[0,1]])$, $Z_{ba}{=}\text{Res}([b,a], [[0,1]])$, $Y_a{=}\text{Res}([a], [[0]])$, $Y_b{=}\text{Res}([b], [[1]])$. For \textsc{VideoChat3-4B}, we extract the 64 post-\texttt{patch\_merger} projector tokens ($D{=}2560$) for $[a,b]$, $[b,a]$, $[a]$, and $[b]$ at $224{\times}224$. We fit (1) closed-form Ridge ($\alpha \in \{10^{-1}\dots 10^4\}$) and (2) a 2-layer MLP (\texttt{Linear(D,1024)} $\to$ \texttt{LN} $\to$ \texttt{GELU} $\to$ \texttt{Dropout(0.1)} $\to$ \texttt{Linear(1024,D)}, AdamW \texttt{lr=1e-3, wd=1e-2}, 40 epochs, batch 256).

\section{OCP Algorithm, Padding Memory, and Frame-Drop Stats}
\label{app:method_details}

\paragraph{Exact \textsc{OCP} Pseudocode.}
Given $T$ frames $\{x_0, \dots, x_{T-1}\}$, group count $G$, and optional cap $L_{\max}$: (1) bilinear-resize each $x_t$ to $32{\times}32$, flatten and scale by $1/255$ to $\phi_t \in [0,1]^{3072}$; (2) compute prefix sums $P_k{=}\sum_{t<k}\phi_t$ and $Q_k{=}\sum_{t<k}\|\phi_t\|_2^2$; (3) for $0 \le i \le j < T$ with $j{-}i{+}1 \le L_{\max}$, $\mathrm{Cost}(i,j){=}(Q_{j+1}{-}Q_i) - \|P_{j+1}{-}P_i\|_2^2/(j{-}i{+}1)$; (4) solve $\mathrm{DP}[g,t]{=}\min_{p}(\mathrm{DP}[g{-}1,p]+\mathrm{Cost}(p,t{-}1))$ over $p \in [\max(g{-}1, t{-}L_{\max}),\, t{-}1]$; (5) backtrack from $(G,T)$.

\begin{proposition}[Constant-Velocity Degeneracy]
\label{prop:degen}
Let $\phi(x_t) = \phi_0 + t \cdot v$ ($v \neq 0$) and $G \mid T$. For any $L_{\max} \ge T/G$, the unique global minimizer of Eq.~\eqref{eq:dp} is the uniform partition $b_g = g(T/G)$.
\end{proposition}
\begin{proof}[Proof sketch]
$\mathrm{Cost}(L) = \|v\|_2^2 \frac{L(L^2-1)}{12}$ is strictly convex for integers $L \ge 1$; Jensen's inequality under $\sum_{g=1}^G L_g = T$ yields $L_g = T/G$.
\end{proof}

\begin{remark}[Static-Segment Overload and Padding Memory]
\label{rem:overload}
On 32-frame long videos with near-static runs, unbounded \textsc{OCP} places many static frames into one group ($p_{95}\max_g|S_g|{=}9.0$). Because \textsc{MiniCPM}'s \texttt{batch\_attn\_forward} calls \texttt{pad\_sequence} across all $G$ groups to length $\max_g|S_g|$, peak VRAM rises $+4.04$\,GB ($20.20{\to}24.24$\,GB) and \textsc{Video-MME} Long drops ($54.78\%{\to}53.33\%$). Setting $L_{\max}{=}3$ caps padding at $3$ ($20.53$\,GB, $54.44\%$), trading $-9.49$ pts on cut-dense 16f \textsc{DE-Bench-Split} ($64.23\%$ vs.\ $73.72\%$; attribute-specific prompt) for bounded memory.
\end{remark}

\paragraph{\textsc{ESSENCE} Rule and Frame-Drop Statistics.}
Following \citet{zhao2026essence}, when mean $\overline{\Delta t} > 2.0$\,s, we unpair all $T$ frames at $1/\sqrt{2}$ per-axis scale rounded to patch alignment ($A{=}32$ for \textsc{Qwen3-VL/3.5}; $A{=}28$ for \textsc{Qwen2.5-VL/GLM}), yielding $2{,}688$ vs.\ $3{,}040$ tokens ($-11.6\%$) on \textsc{Qwen3-VL} 32f. Across 40 sampled videos per benchmark under unbounded \textsc{OCP} ($G{=}T/2$), rigid $t{=}2$ drop rates and singleton fractions increase monotonically: \textbf{DE-Bench (16f)} $23.1\%$ drop / $46.2\%$ singletons / $p_{95}\max|S_g|{=}6.0$; \textbf{LongVideoBench (32f)} $26.9\%$ / $53.8\%$ / $9.0$; \textbf{Video-MME Long (32f)} $27.0\%$ / $53.9\%$ / $9.0$; \textbf{LVBench 1h (32f)} $28.7\%$ / $57.3\%$ / $9.1$.

\section{Section 4 Post-Training Details}
\label{app:posttrain}

\paragraph{Layer-0 Sum--Diff 3-Stage Probe Results (\textsc{Qwen3.5-2B}).}
We trained \textsc{Qwen3.5-2B} with $W_0{=}S{+}D, W_1{=}S{-}D$ initialized from the pretrained weights ($S{=}\frac{1}{2}(W_0{+}W_1)$ frozen, $D{=}\frac{1}{2}(W_0{-}W_1)$ trainable for step-0 bit-equivalence; AdamW \texttt{wd=0.01}) across $\approx 24.7$K unique clips (Stages 1--2 share $5.5$K clips; Stage 3 uses $19{,}200$ SFT samples): (1) Visual MSE warmup (200 steps $\times$ global batch size 32, \texttt{lr=2e-5}, \texttt{diff\_mult=20}, linear decoder, teacher-variance-normalized MSE, image anchor weight $2.0$), (2) Oracle KL + hidden-difference MSE (120 steps $\times$ batch size 32, \texttt{lr=1e-5}, \texttt{diff\_mult=20}, $\tau{=}2.0$), and (3) general video SFT (600 steps $\times$ batch size 32, \texttt{lr=5e-6}, \texttt{diff\_mult=3.0}, full model unfrozen). The targeted cross-cut positive control uses the same \texttt{SumDiffConv3d} module on 100\% unrelated cross-cut pairs on a single GPU (200 steps $\times$ batch size 4, 2-layer GELU MLP decoder, raw MSE, \texttt{lr=1e-4}, \texttt{diff\_mult=3.0}, image anchor weight $0.1$). Table~\ref{tab:app_2b_stages} shows $R^2_{\text{diff}}$ never recovers across any stage.

\begin{table}[ht]
    \centering
    \footnotesize
    \setlength{\tabcolsep}{6pt}
    \begin{tabular}{lcccc}
        \toprule
        \textbf{Qwen3.5-2B Stage} & $R^2_{\text{sum}}$ & $R^2_{\text{diff}}$ & $R^2_{a}$ & $R^2_{b}$ \\
        \midrule
        Pretrained Base & $0.232$ & $0.015$ & $0.168$ & $0.102$ \\
        Stage 1 MSE (Control / Sum--Diff) & $0.246$ / $0.259$ & $0.026$ / $0.001$ & $0.190$ / $0.144$ & $0.104$ / $0.147$ \\
        Stage 2 KL (Control / Sum--Diff) & $0.279$ / $0.201$ & $0.010$ / $0.006$ & $0.174$ / $0.126$ & $0.148$ / $0.103$ \\
        Stage 3 SFT (Control / Sum--Diff) & $0.231$ / $0.226$ & $0.015$ / $0.013$ & $0.165$ / $0.158$ & $0.102$ / $0.102$ \\
        \bottomrule
    \end{tabular}
    \caption{\textbf{Post-merger probe $R^2$ across all three \textsc{Qwen3.5-2B} Sum--Diff stages.}}
    \label{tab:app_2b_stages}
\end{table}

\paragraph{42M Post-ViT Gated Residual Multiplexer (\textsc{Qwen3-VL-8B}).}
For post-ViT pairs $(H_a, H_b) \in \mathbb{R}^{M \times D}$ ($D{=}4096$), with $\bar{H}{=}\frac{1}{2}(H_a{+}H_b)$, $\Delta{=}H_a{-}H_b$, and zero-preserving $\mathrm{RMS}_0(\Delta)$:
\begin{align}
    g &= \tanh\!\left(W_{\text{gate}}\,\mathrm{RMS}_0(\Delta)\right), \nonumber \\
    u &= \mathrm{SiLU}\!\left(W_{\text{in}}\,[\mathrm{LN}(\bar{H}),\, \mathrm{RMS}_0(\Delta)]\right), \nonumber \\
    Z &= \bar{H} + W_{\text{out}}(u \odot g),
\end{align}
with bias-free $W_{\text{gate}}$ and zero-init $W_{\text{out}}$ (bit-for-bit image invariant at $\Delta{=}0$). One main merger (bottleneck width $b{=}1024$) + three DeepStack mergers ($b{=}512$) total $42.0$M params, trained with rank-32 LoRA ($\alpha{=}64$, dropout $0.05$, \texttt{q/k/v/o/gate/up/down\_proj}) and Oracle KL ($\mathcal{L}_{\text{SFT}} + 0.5\mathcal{L}_{\text{KL}}$, $\tau{=}2.0$, AdamW \texttt{wd=0.01}, \texttt{lr\_lora=2e-5}, \texttt{lr\_mux=1e-4}, 30-step warmup, global batch size $32$, 350 steps $= 11{,}200$ \textsc{LLaVA-Video} clips, frozen ViT).

\section{Exact Statistical Ledger, 32f Decoupling, and 16f Latency}
\label{app:extended}

\begin{table}[ht]
    \centering
    \footnotesize
    \setlength{\tabcolsep}{6pt}
    \begin{tabular}{llccc}
        \toprule
        \textbf{Comparison (Task, $N$)} & \textbf{Model} & $\Delta$ & $(b, c)$ & \textbf{Exact $p$} \\
        \midrule
        Base vs.\ Orc (Bind, 197) & \textsc{MiniCPM} P2 & $-14.72$ & $(8, 37)$ & $1.54{\times}10^{-5}$ \\
        OCP vs.\ Base (Bind, 197) & \textsc{MiniCPM} P2 & $+11.17$ & $(32, 10)$ & $9.41{\times}10^{-4}$ \\
        L3 vs.\ Base (Bind, 197) & \textsc{MiniCPM} P2 & $+6.60$ & $(27, 14)$ & $5.96{\times}10^{-2}$ \\
        Base vs.\ Orc (Bind, 197) & \textsc{MiniCPM} P4 & $-18.78$ & $(9, 46)$ & $4.34{\times}10^{-7}$ \\
        OCP vs.\ Base (Bind, 197) & \textsc{MiniCPM} P4 & $+5.58$ & $(21, 10)$ & $7.08{\times}10^{-2}$ \\
        Base vs.\ Orc (Bind, 197) & \textsc{VideoChat3-4B} & $-13.20$ & $(11, 37)$ & $2.22{\times}10^{-4}$ \\
        OCP vs.\ Base (Bind, 197) & \textsc{VideoChat3-4B} & $+0.51$ & $(20, 19)$ & $1.00$ \\
        Base vs.\ Orc (Bind, 197) & \textsc{Qwen3-VL-8B} & $-16.75$ & $(5, 38)$ & $2.50{\times}10^{-7}$ \\
        OCP vs.\ Base (Bind, 197) & \textsc{Qwen3-VL-8B} & $+10.15$ & $(33, 13)$ & $4.53{\times}10^{-3}$ \\
        Base vs.\ Orc (Bind, 197) & \textsc{Qwen2.5-VL-7B} & $-17.26$ & $(10, 44)$ & $3.39{\times}10^{-6}$ \\
        OCP vs.\ Base (Bind, 197) & \textsc{Qwen2.5-VL-7B} & $+8.12$ & $(29, 13)$ & $1.95{\times}10^{-2}$ \\
        Base vs.\ Orc (Bind, 197) & \textsc{GLM-4.1V-9B} & $-25.38$ & $(6, 56)$ & $2.97{\times}10^{-11}$ \\
        OCP vs.\ Base (Bind, 197) & \textsc{GLM-4.1V-9B} & $+15.74$ & $(50, 19)$ & $2.44{\times}10^{-4}$ \\
        Base vs.\ Orc (Bind, 197) & \textsc{Qwen3.5-2B} & $-10.66$ & $(8, 29)$ & $7.53{\times}10^{-4}$ \\
        OCP vs.\ Base (Bind, 197) & \textsc{Qwen3.5-2B} & $+11.68$ & $(34, 11)$ & $8.24{\times}10^{-4}$ \\
        OCP vs.\ Rand (Abl., 137) & \textsc{MiniCPM} P2 & $+8.76$ & $(24, 12)$ & $6.52{\times}10^{-2}$ \\
        OCP vs.\ Rand (Abl., 137) & \textsc{Qwen3-VL-8B} & $+13.87$ & $(28, 9)$ & $2.56{\times}10^{-3}$ \\
        \midrule
        Base vs.\ Orc (Obj., 400) & \textsc{VideoChat3-4B} & $-8.25$ & $(10, 43)$ & $5.55{\times}10^{-6}$ \\
        Base vs.\ Orc (Attr., 400) & \textsc{VideoChat3-4B} & $-1.50$ & $(11, 17)$ & $3.45{\times}10^{-1}$ \\
        Sum--Diff vs.\ Control (Bind, 137) & \textsc{Qwen3.5-2B} & $-4.38$ & $(5, 11)$ & $2.10{\times}10^{-1}$ \\
        Multiplexer vs.\ Control (Bind, 137) & \textsc{Qwen3-VL-8B} & $+3.65$ & $(14, 9)$ & $4.05{\times}10^{-1}$ \\
        OCP vs.\ Base (LVB, 1337) & \textsc{Qwen2.5-VL-7B} & $+2.47$ & $(95, 62)$ & $1.04{\times}10^{-2}$ \\
        ESS vs.\ OCP (VMME, 2700) & \textsc{Qwen3-VL-8B} & $+1.74$ & $(176, 129)$ & $8.33{\times}10^{-3}$ \\
        \bottomrule
    \end{tabular}
    \caption{\textbf{Exact two-sided McNemar test ledger and per-model text-only blind accuracies.} $b$ counts items where the first-listed method is correct and the second is wrong; $c$ is the reverse. Abbreviations: Orc = Oracle, L3 = \textsc{OCP} ($L_{\max}{=}3$), Rand = Random Contiguous, LVB = \textsc{LongVideoBench}, VMME = \textsc{Video-MME}. Split-137 Base vs.\ Oracle $(b,c,p)$: \textsc{MiniCPM} P2 $(3,31,7.66{\times}10^{-7})$, P4 $(1,39,7.46{\times}10^{-11})$, \textsc{VideoChat3-4B} $(9,29,1.66{\times}10^{-3})$, \textsc{Qwen3-VL} $(4,35,3.35{\times}10^{-7})$, \textsc{Qwen2.5-VL} $(9,36,6.57{\times}10^{-5})$, \textsc{GLM-4.1V} $(5,49,3.89{\times}10^{-10})$, \textsc{Qwen3.5-2B} $(4,23,3.11{\times}10^{-4})$. Per-model text-only blind accuracy on \textsc{DE-Bench} ($n{=}197$, neutral prompt): \textsc{Qwen2.5-VL-7B} $34.01\%$, \textsc{MiniCPM-V-4.5} $35.53\%$, \textsc{GLM-4.1V-9B} $35.53\%$, \textsc{Qwen3.5-2B} $35.53\%$, \textsc{Qwen3-VL-8B} $40.61\%$, \textsc{VideoChat3-4B} $41.12\%$, \textsc{InternVL3.5-8B} $47.21\%$.}
    \label{tab:app_mcnemar}
\end{table}

\clearpage
\begin{table}[ht]
    \centering
    \footnotesize
    \setlength{\tabcolsep}{6pt}
    \begin{tabular}{llcc}
        \toprule
        \textbf{Model} & \textbf{32-Frame Mode} & \textbf{Avg Tok.} & \textbf{Binding (137)} \\
        \midrule
        \multirow{6}{*}{\textsc{MiniCPM-V-4.5}} & Pack-1 (Oracle) & $2048$ & $64.96$ \\
         & Pack-2 (decouples cuts) & $1024$ & $67.88$ \\
         & \textsc{OCP} Pack-2 (unb.) & $1024$ & $62.77$ \\
         & \textsc{OCP} Pack-2 ($L_{\max}{=}3$) & $1024$ & $63.50$ \\
         & Pack-4 (re-crosses cuts) & $512$ & $\mathbf{54.01}$ ($-10.95$) \\
         & \textsc{OCP} Pack-4 & $512$ & $59.12$ ($+5.11$) \\
        \midrule
        \multirow{3}{*}{\textsc{Qwen3-VL-8B}} & Base $1\times$ & $3008$ & $53.28$ \\
         & \textsc{OCP} $1\times$ & $3008$ & $56.20$ \\
         & Oracle $2\times$ & $6017^*$ & $62.04$ \\
        \bottomrule
    \end{tabular}
    \caption{\textbf{32-frame grid-decoupling experiment on \textsc{DE-Bench-Split} ($n{=}137$, attribute-specific prompt).} Bold marks re-triggered Pack-4 collapse; $^*$mean token count across variable-aspect-ratio videos.}
    \label{tab:app_32f}
\end{table}

\paragraph{Dual-OCR McNemar, VideoMMMU-P, and 16f Latency.}
\begin{itemize}
    \setlength{\itemsep}{1pt}
    \setlength{\parskip}{0pt}
    \item \textbf{Dual-Shot OCR Any-1 (\textsc{OCP} vs.\ \textsc{ESSENCE}):} \textsc{Qwen2.5-VL} ($b{=}12, c{=}3, p{=}0.035$), \textsc{Qwen3.5-9B} ($17/7, p{=}0.064$), \textsc{Qwen3-VL} ($11/4, p{=}0.118$); Both-Exact $p{=}1.00$ on all three.
    \item \textbf{\textsc{VideoMMMU-Perception} ($n{=}300$, 32f):} \textsc{MiniCPM} drops Pack-1 $73.33\% \to$ Pack-2 $68.67\%$ and recovers to $70.33\%$ under \textsc{OCP} (both unbounded and $L_{\max}{=}3$); \textsc{Qwen3-VL} scores $75.00\%$ (Base) / $75.00\%$ (\textsc{OCP}) / $74.67\%$ (\textsc{ESSENCE}) / $77.33\%$ (Oracle); \textsc{Qwen2.5-VL} scores $64.67\%$ (Base) / $62.00\%$ (\textsc{OCP}) / $65.33\%$ (\textsc{ESSENCE}).
    \item \textbf{16-Frame Single-H200 Latency (18 timed videos):} \textsc{Qwen3-VL} GPU TTFT / E2E / VRAM is $101.9 / 101.9$\,ms / $16.90$\,GB (Base), $100.4 / 116.6$\,ms / $16.90$\,GB (\textsc{OCP}, solver $1.30$\,ms + PIL $14.95$\,ms), $102.2 / 104.1$\,ms / $16.87$\,GB (\textsc{ESSENCE}, $1.88$\,ms prep), $186.6 / 186.6$\,ms / $17.35$\,GB (Oracle). \textsc{MiniCPM} (16f) GPU TTFT / VRAM: $315.2$\,ms / $20.12$\,GB (Pack-1), $304.0$\,ms / $20.12$\,GB (Pack-2), $323.8$\,ms / $20.48$\,GB (Unb.\ OCP), $310.1$\,ms / $20.12$\,GB ($L_{\max}{=}3$).
\end{itemize}

\end{document}